\pdfoutput=1
\documentclass[conference]{IEEEtran}
\IEEEoverridecommandlockouts

\usepackage{amsmath,amssymb}
\usepackage{graphicx}
\usepackage[caption=false,font=footnotesize,farskip=2pt,captionskip=2pt]{subfig}
\usepackage{cite}
\usepackage{url}

\newcommand{\R}{\mathbb{R}}
\newcommand{\SO}{\mathrm{SO}(3)}
\newcommand{\SE}{\mathrm{SE}(3)}
\newcommand{\vex}{\operatorname{vex}}
\newcommand{\tr}{\operatorname{tr}}
\newcommand{\Pa}{\mathbb{P}_{\mathrm{a}}}
\newcommand{\sk}[1]{(#1)^{\!\sim}}
\newcommand{\Om}{\Omega}
\newcommand{\Omh}{\hat\Omega}
\newcommand{\eb}[1]{e_{b,#1}}
\newcommand{\kP}[1]{k_{P,#1}}
\newcommand{\kI}[1]{k_{I,#1}}
\newcommand{\Vo}{V_{\mathrm{o}}}
\newcommand{\Vod}{V_{\mathrm{o},\delta}}
\newcommand{\eps}{\varepsilon}
\newcommand{\epsb}{\bar\varepsilon}

\newtheorem{theorem}{Theorem}
\newtheorem{proposition}{Proposition}
\newtheorem{assumption}{Assumption}

\begin{document}

\title{Modular Geometric Complementary Filtering of Distributed IMUs and Deformation Observation for a Flexible Link}

\author{\IEEEauthorblockN{Sadeq Yaqubi, Amir Hossein Barjini, and Jouni Mattila\thanks{This work was supported by the Research Council of Finland under the project ``Nonlinear PDE-model-based control of flexible manipulators'' (Grant No.~355664). (Corresponding author: S.~Yaqubi.)}}
\IEEEauthorblockA{Department of Automation Technology and Mechanical Engineering, Tampere University, Finland\\
\{sadeq.yaqubi, amirhossein.barjini, jouni.mattila\}@tuni.fi}}

\maketitle

\begin{abstract}
Model-based control of flexible manipulators uses the link attitude, twist and deformation; joint encoders measure the joint motion but not the deformation. This paper develops a modular observer for a network of inertial measurement units (IMUs) on one flexible link. The specific forces of neighbouring IMUs give relative-rotation measurements whose conditioning and error sources are made explicit. The network is observed by one complementary filter on the rotation group per IMU pair, with one gyro-bias estimate per IMU, and the bias updates share the pair innovations so that the observer Lyapunov function is a sum of per-pair and per-IMU terms. The estimation errors converge under exact reconstruction, exponentially from small initial errors, and are locally input-to-state stable with respect to reconstruction errors, gyro noise and bias drift; adding an IMU adds one pair and one bias estimate, and a moving base couples through a single interface term. Mode shapes convert the estimated rotations into the deformation field and the end point pose and twist. On a 4.5\,m hydraulic flexible link with five IMUs and a laser tracker, after initialization the observer follows the end point pitch through the vibration within 3\,mrad, where a coordinate IMU chain deviates by up to 27\,mrad, and reconstructs the first bending mode with 82\,\% of its amplitude.
\end{abstract}

\section{Introduction}
Flexible manipulators combine large rigid-body motion with elastic deformation governed by a partial differential equation (PDE) \cite{Li2024,Boyer2021}. Model-based controllers for them, PDE-based ones in particular, use the link attitude, the twist and the deformation field \cite{YaqubiTASE,Mohsenipour2024,YaqubiTAC}, and joint encoders measure the joint motion but not the deformation. Estimating them is difficult: the deformation is distributed while the sensors are local, the rigid motion is nonlinear and three-dimensional, and the measurements are corrupted by the vibration they are meant to reveal. Two strategies dominate. The first fuses local sensors with a discretized elastic model \cite{Staufer2012,Kitzinger2026}, so that the truncation of the assumed modes or finite elements \cite{Walsh2015} and the model parameters enter the estimate. The second reconstructs joint angles and deformation kinematically from inertial measurement units (IMUs) along the link with complementary filters \cite{Vihonen2017,TahamipourCASE,TahamipourTASE,BarjiniECC}; it needs no dynamic model, but it filters angle coordinates in a plane, one filter per angle, and has no stability analysis of its own.

Such an analysis matters once the estimates are fed back, since for nonlinear systems an observer and a controller that are each stable need not be stable together \cite{Khalil2002}. PDE observers \cite{Yang2015,YaqubiRNC} provide Lyapunov functionals on the infinite-dimensional state, but rely on boundary measurements and are derived for one configuration. In subsystem-based designs such as virtual decomposition control \cite{Zhu2010,Koivumaki2022}, the stability certificate is assembled from per-subsystem Lyapunov functions, and decentralized observers with the same structure exist for rigid manipulators with measured joint positions \cite{Humaloja2022}. The modular Lie-algebraic PDE controller of \cite{YaqubiTAC} certifies a serial flexible manipulator in this way, link by link, but takes the link configurations, twists and deformation as measured. An IMU estimator meant to supply such a controller should therefore have a Lyapunov function of the same modular structure, which the cited coordinate IMU chains do not provide.

Nonlinear complementary filters on $\SO$ \cite{Mahony2008,Trumpf2012} and invariant filters \cite{Barrau2017,Hartley2020} replace angle coordinates by rotation errors and give strong convergence guarantees for one rigid body, within the topological limits of \cite{Bhat2000}. For multibody systems, relative kinematics on Lie groups reduces the coupling between bodies to relative rotations and their rates \cite{Featherstone2008,Muller2018}, and screw-theoretic PDE models carry this structure to flexible links \cite{YaqubiAMM,YaqubiND}. An IMU network on a flexible link is a small multibody estimation problem of this kind: the relative rotation of two IMUs is the joint rotation or the bending of the section between them, gravity and the joint constraint make it observable from their specific forces, and the gyros propagate it. A geometric observer for such a network, whose Lyapunov function decomposes over the IMUs as that of the controller decomposes over the links, has not, to the authors' knowledge, been reported.

This paper develops such an observer for one flexible link, the building block of an IMU network on a manipulator. Three contributions are made. First, the reconstruction of the relative rotations from specific forces is made explicit: a compensated force correspondence, its conditioning and three types of directions, giving rotation measurements whose error is filtered rather than removed (Section~\ref{sec:prelim}). Second, the network is observed with one complementary filter on $\SO$ \cite{Mahony2008} per IMU pair and one gyro-bias estimate per IMU, with innovations shared so that the bias terms cancel and the observer Lyapunov function is a sum of per-pair and per-IMU terms. The observer converges under exact reconstruction, exponentially from small initial errors, and is locally input-to-state stable (ISS) with respect to reconstruction errors, noise and bias drift; an added IMU adds one pair and one bias estimate without changing the others, and a moving base couples through a single interface term (Section~\ref{sec:observer}). Third, mode shapes convert the estimated rotations into the deformation field and the end point pose and twist with explicit error bounds (Section~\ref{sec:modal}), and the observer is validated on a 4.5\,m hydraulic flexible link with five IMUs against a laser tracker and a coordinate IMU chain (Section~\ref{sec:exp}).

\section{Model and Measurements}\label{sec:prelim}
\subsection{Notation and link model}
A tilde denotes the skew-symmetric matrix of a vector, $\tilde xy=x\times y$, written $\sk{x}$ for compound expressions; $\vex$ is its inverse and $\Pa(A):=(A-A^{\top})/2$. A hat denotes an online estimate, $e_x,e_y,e_z$ are the unit vectors, $R_y(\cdot)$ and $R_z(\cdot)$ the elementary rotations, and subscripts $x,y,z$ denote components. For a rotation matrix $E$ with angle $\vartheta\in[0,\pi]$, and for $x\in\R^3$, $A\in\R^{3\times3}$,
\begin{equation}\label{eq:angle}
\tr(I_3-E)=2(1-\cos\vartheta),\qquad \|\vex\Pa(E)\|=\sin\vartheta ,
\end{equation}
\begin{equation}\label{eq:identities}
\begin{aligned}\tr(\tilde x A)&=-2x^{\top}\vex\Pa(A),\\ A^{\top}\tilde x+\tilde x A&=\sk{(\tr(A)I_3-A)x}.\end{aligned}
\end{equation}

\begin{figure}[t]
\centering
\includegraphics[width=\columnwidth]{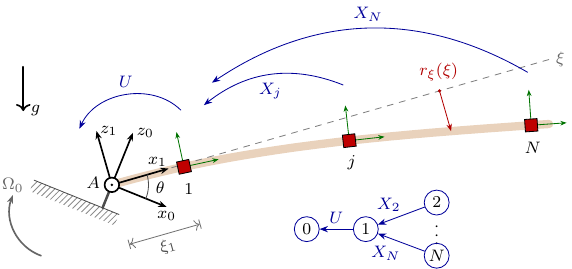}
\caption{Flexible link on a base frame $F_0$, fixed or moving with angular velocity $\Om_0$; revolute joint with axis $A$ and angle $\theta$; link frame $F_1$ clamped at the root; IMUs $1$, $j$ and $N$ with their cross-section frames (green); deformation $r_\xi(\xi)$ from the reference axis (dashed); pair rotations $U$ and $X_j$, from child to parent (blue), and the pair tree of the star layout.}
\label{fig:geom}
\end{figure}

The link is an Euler--Bernoulli beam parametrized by $\xi\in[0,L]$ along the $x$ axis of the link frame $F_1$ and clamped at the joint (Fig.~\ref{fig:geom}). With deformation $r_\xi(\xi,t)$, the centreline is $\xi e_x+r_\xi$, with $r_\xi(0)=0$ and $r'_{\xi y}(0)=r'_{\xi z}(0)=0$, a prime denoting $\partial/\partial\xi$. The cross-section rotation $S(\xi)\in\SO$ relative to $F_1$ maps the reference axis onto the unit tangent,
\begin{equation}\label{eq:EB}
S\,e_x=(e_x+r'_\xi)/\|e_x+r'_\xi\| ;
\end{equation}
torsion is not modelled, so $S=R_z(\phi_z)R_y(\phi_y)$ with the lateral and in-plane bending angles $\phi_z$, $\phi_y$ fixed by \eqref{eq:EB}. The revolute joint at $\xi=0$ rotates $F_1$ relative to the base frame $F_0$ about the axis $A$, $R_J=R_{J,0}\exp(\theta\tilde A)$. The base, fixed or moving, is node~0 of the IMU network, with angular velocity $\Om_0$ and joint-point specific force $\bar f_0$ in $F_0$: for a fixed base, $\Om_0=0$ and $\bar f_0=-g$, with $g$ the gravity vector; for a moving base, a base IMU or estimator supplies them, and their errors enter the analysis as inputs.

\subsection{IMU network and pair rotations}
IMU $j=1,\dots,N$ is mounted at the station $\xi_j$, $0\le\xi_1<\dots<\xi_N\le L$, with its mounting rotation removed, so that its frame is the cross-section frame there; $\Om_j$ is its angular velocity in its own frame and $p_j$ its position. IMU~1 is the base IMU of the link. The IMUs form a star layout (Fig.~\ref{fig:geom}): the joint pair $U$ connects node~0 to IMU~1, and the in-link pairs $X_j$ connect IMU~1 to IMU~$j=2,\dots,N$. A pair $Z$ has a parent $p$ and a child $c$, $(p,c)=(0,1)$ for $U$ and $(1,j)$ for $X_j$, and its rotation maps the frame of $c$ to that of $p$:
\begin{equation}\label{eq:pairs}
R_U=R_J\,S(\xi_1),\qquad R_{X_j}=S(\xi_1)^{\top}S(\xi_j).
\end{equation}
$R_{X_j}$ is the bending of the section between IMU~1 and IMU~$j$, and $R_U$ the joint rotation, together with the bending at $\xi_1$ when IMU~1 is not at the root. The attitude of IMU~$j$ relative to $F_0$ is $R_UR_{X_j}$, and each pair obeys
\begin{equation}\label{eq:Rkin}
\dot R_Z=R_Z\tilde\Om_c-\tilde\Om_pR_Z .
\end{equation}
Any pairing that forms a tree rooted at node~0 can be treated in the same way. The gyro and accelerometer of IMU~$j$ read
\begin{equation}\label{eq:meas}
y_j=\Om_j+b_j+n_j,\qquad f_j=R_j^{\top}(\ddot p_j-g)+n_{a,j},
\end{equation}
with $R_j$ and $p_j$ the attitude and position in an inertial frame, bias $b_j$ and noises $n_j$, $n_{a,j}$.

\subsection{Rotation measurements from specific forces}\label{sec:accel}
Reconstruction uses a compensated specific-force correspondence
\begin{equation}\label{eq:corr}
u_p\simeq R_Z\,u_c ,
\end{equation}
with $u_c$ and $u_p$ referred to the same physical point, or with their acceleration difference compensated, and expressed in the child and parent frames. For the joint pair the common point is the joint point. With $\rho_k$ its position relative to node $k$ in the frame of $k$,
\begin{equation}\label{eq:fbar}
\bar f_k:=f_k+\dot\Om_k\times\rho_k+\Om_k\times(\Om_k\times\rho_k)
\end{equation}
adds the tangential and centripetal accelerations that transfer the reading to the joint point, and $(u_p,u_c)=(\bar f_0,\bar f_1)$ \cite{TahamipourCASE},\cite[eq.~(16)]{TahamipourTASE}. For an in-link pair, let $\ell_j$ be the position of IMU~$j$ relative to IMU~1 in the frame of IMU~1. Differentiating $p_j=p_1+R_1\ell_j$ twice gives, without noise,
\begin{equation}\label{eq:sf}
R_{X_j}f_j=f_1+(\dot{\tilde\Om}_1+\tilde\Om_1^2)\ell_j+2\tilde\Om_1\dot\ell_j+\ddot\ell_j ,
\end{equation}
and $(u_p,u_c)=(f_1+(\dot{\tilde\Om}_1+\tilde\Om_1^2)\ell_j,\,f_j)$ with the reference offset $\ell_j=(\xi_j-\xi_1)e_x$. The rates in the lever-arm terms are the raw gyro readings and a filtered derivative. The joint-point compensation is exact for rigid offsets and ideal measurements; the in-link reconstruction, and the joint reconstruction when IMU~1 is not at the root, retain the deformation acceleration and the deformation part of the offsets in the reconstruction error.

A specific force $u_p\neq0$ resolves a rotation axis $a$, expressed in the parent frame, if $a\times u_p\neq0$, and not the rotation about $u_p$; one correspondence resolves at most two directions. A single unknown angle about $a$ is reconstructed when $\|a\times u_p\|/\|u_p\|\ge s_{\min}>0$; for $R_Z=R_{Z,0}\exp(\theta\tilde A)$, with $w:=R_{Z,0}^{\top}u_p$,
\begin{equation}\label{eq:atan2}
\check\theta=\operatorname{atan2}\big(A^{\top}(u_c\times w),\,(A\times u_c)^{\top}(A\times w)\big),
\end{equation}
as in \cite{TahamipourTASE}. For two bending angles the reconstruction uses $R_{X_j}=R_z(\phi_z)R_y(\phi_y)$, exact with IMU~1 at the root or in planar bending, its mismatch otherwise entering the reconstruction error. With the axes $a_y=R_z(\phi_z)e_y$ and $a_z=e_z$ in the parent frame, the smallest singular value of the normalized sensitivity matrix $[a_y\times u_p,\ a_z\times u_p]/\|u_p\|$ is
\begin{equation}\label{eq:s2}
s_2=|u_p^{\top}R_z(\phi_z)e_x|/\|u_p\| ,
\end{equation}
the component of $u_p$ along the laterally rotated beam axis, and the two angles are solved from \eqref{eq:corr} on the admissible branch when $s_2\ge s_{\min}$.

Each direction is then (i) reconstructed from \eqref{eq:corr} when so conditioned; (ii) prescribed by a fixed bending prior when it is not, with the remaining angle reconstructed from the reduced correspondence $R_z(\phi_z^{\mathrm{pr}})^{\top}u_p=R_y(\phi_y)u_c$ by \eqref{eq:atan2} under the single-angle test; or (iii) propagated from the corrected gyros, for a joint that is never resolved, such as a joint with vertical axis on a fixed base. The prior is not adapted, and its mismatch enters the reconstruction error. A type~(iii) angle drifts at most with the integrated bias error, a bound but not convergence, and is excluded below. The joint pair is reconstructed by \eqref{eq:atan2} with IMU~1 at the root, where $R_U=R_J$, or with $A$ the in-plane bending axis, where the angle of $U$ about $A$ is $\theta+\phi_y(\xi_1)$ and the lateral bending at $\xi_1$ is set to its prior; in general $R_U$ has three degrees of freedom, more than one correspondence resolves. The reconstructed rotation is written
\begin{equation}\label{eq:Rcheck}
\check R_Z=\exp(\tilde d_Z)\,R_Z ,
\end{equation}
so that $d_Z$ depends only on the sensor errors, the uncompensated accelerations, the prior mismatch and the true motion. $\check R_Z$ is the reconstructed measurement supplied to the observer, not its filtered state: it contains the vibration and the uncompensated accelerations before complementary filtering, and the observer filters it with the gyros.

\begin{assumption}[Reconstruction error]\label{as:lf}
Every direction is of type (i) or (ii), and $\|d_Z(t)\|\le\bar d_Z$ for every pair on $[0,T]$.
\end{assumption}
For a revolute pair, \eqref{eq:atan2} is the signed angle about $A$ between the projections of $u_c$ and $w$ normal to $A$, so that with errors $\delta_c$, $\delta_w$ below $\|A\times u_c\|$, $\|d_Z\|=|\check\theta-\theta|\le\frac{\pi}{2}(\|\delta_c\|+\|\delta_w\|)/\|A\times u_c\|$; for two bending angles the bound holds to first order with $\|A\times u_c\|$ replaced by $s_2\|u_p\|$. For a prior-completed direction, $\bar d_Z$ restricts the admissible motion and is not made small by the IMUs.

\subsection{Coordinate complementary filter}
The coordinate IMU chains \cite{TahamipourCASE,TahamipourTASE,BarjiniECC} filter one angle per pair with $\hat x=F_Lx_m+F_Hy/s$, $F_L=(k_Ps+k_I)/(s^2+k_Ps+k_I)$, $F_H=1-F_L$, where $x_m$ is the accelerometer-reconstructed angle, \eqref{eq:atan2} after compensation, and $y$ its gyro-based rate. In the time domain,
\begin{equation}\label{eq:cf_time}
\dot{\hat x}=y-\hat b+k_P(x_m-\hat x),\qquad \dot{\hat b}=-k_I(x_m-\hat x),
\end{equation}
since eliminating $\hat b=-(k_I/s)(x_m-\hat x)$ gives $(s^2+k_Ps+k_I)\hat x=(k_Ps+k_I)x_m+s\,y$. With $x_m=x$, $e=x-\hat x$ and $e_b=b-\hat b$, $\frac{d}{dt}(\frac12e^2+\frac{1}{2k_I}e_b^2)=-k_Pe^2$. This motivates the correction structure of the observer below, which evolves rotation matrices directly.

\section{Geometric IMU Observer}\label{sec:observer}
For each pair $Z$, $R_Z$ denotes the true rotation, $\check R_Z$ its reconstruction \eqref{eq:Rcheck}, and $\hat R_Z\in\SO$ the observer state. The implementable innovation is $\eps_Z:=\vex\Pa(\check R_Z\hat R_Z^{\top})$; the true error $E_Z:=\hat R_ZR_Z^{\top}$ is used only in the analysis. For rotations about one axis $a$, $\eps_Z=\sin(\check\theta-\hat\theta)\,a$, which agrees with $x_m-\hat x$ in \eqref{eq:cf_time} to first order; rotation errors compose along the network, which angle coordinates do not in three dimensions.

\subsection{Observer equations}
With $\Omh_j:=y_j-\hat b_j$ for $j\ge1$ and $\Omh_0$ the base rate ($\Omh_0=0$ for a fixed base),
\begin{align}
\dot{\hat R}_U&=\hat R_U\tilde{\Omh}_1-\tilde{\Omh}_0\hat R_U+\kP{U}\tilde\eps_U\hat R_U,\label{eq:obs_U}\\
\dot{\hat R}_{X_j}&=\hat R_{X_j}\tilde{\Omh}_j-\tilde{\Omh}_1\hat R_{X_j}+\kP{X_j}\tilde\eps_{X_j}\hat R_{X_j},\label{eq:obs_X}\\
\dot{\hat b}_1&=-\kI{1}\Big(\hat R_U^{\top}\eps_U-\sum_{j=2}^{N}\eps_{X_j}\Big),\label{eq:obs_b1}\\
\dot{\hat b}_j&=-\kI{j}\,\hat R_{X_j}^{\top}\eps_{X_j},\qquad j=2,\dots,N.\label{eq:obs_bj}
\end{align}
The observer changes $\hat R_Z$, not $\check R_Z$: the gyros propagate the state, the comparison with $\check R_Z$ corrects its drift, and $\kP{Z}$ sets the correction strength, approximately the bandwidth below which $\check R_Z$ is trusted. A small innovation therefore means agreement with the reconstruction; accuracy remains conditional on $\bar d_Z$, and a persistent reconstruction offset is not removed by filtering.

Each bias is expressed in its IMU frame. Since $\eps_Z$ is in the parent frame, the child update uses $\hat R_Z^{\top}\eps_Z$, whereas the parent uses $\eps_Z$ with the opposite sign, and each IMU combines the innovations of all its pairs: IMU~1 is the child of $U$ and the parent of every $X_j$. The bias is estimated per IMU, and not per pair, because the relative-rate bias $b_c-R_Z^{\top}b_p$ of a pair varies with $R_Z$ even for constant sensor biases, whereas each $b_j$ is constant and shared by the pairs of IMU~$j$. The innovations are evaluated from the current pair states before the bias update, so no correction sweep along the network is needed. A gate as in \cite{TahamipourTASE} may scale $\kP{Z}$ between positive bounds, but not $\kI{j}$. The rotation updates \eqref{eq:obs_U}, \eqref{eq:obs_X} read uniformly, for a pair $Z$ with parent $p$ and child $c$,
\begin{equation}\label{eq:obs_R}
\dot{\hat R}_Z=\hat R_Z\tilde{\Omh}_c-\tilde{\Omh}_p\hat R_Z+\kP{Z}\tilde\eps_Z\hat R_Z ,
\end{equation}
the form used in the analysis. With sample period $T_s$, the first-order update $\hat R_Z^{+}=\exp(T_s\sk{\kP{Z}\eps_Z-\Omh_p})\,\hat R_Z\exp(T_s\tilde{\Omh}_c)$ keeps $\hat R_Z$ on $\SO$ at a cost linear in $N$; the analysis is in continuous time.

\subsection{Modular stability}\label{sec:stab}
For a pair $Z$, let $\vartheta_Z$ be the angle of $E_Z$, $\epsb_Z:=-\vex\Pa(E_Z)$ and $w_Z:=\hat R_Z\eb{c}-\eb{p}$, where $\eb{j}:=b_j-\hat b_j$ for $j\ge1$ and $\eb{0}:=\Omh_0-\Om_0$ is the rate error of the base, zero for a fixed base. From \eqref{eq:Rkin} and \eqref{eq:obs_R}, without noise,
\begin{equation}\label{eq:err_E}
\dot E_Z=\sk{w_Z+\kP{Z}\eps_Z}E_Z+E_Z\tilde\Om_p-\tilde\Om_pE_Z ,
\end{equation}
and $\eps_Z=\vex\Pa(\exp(\tilde d_Z)E_Z^{\top})$, which equals $\epsb_Z$ when $d_Z=0$. The error system contains neither the input nor the link dynamics. The observer function
\begin{equation}\label{eq:Vo}
\Vo:=\sum_{Z}\tr(I_3-E_Z)+\sum_{j=1}^{N}\frac{\|\eb{j}\|^2}{\kI{j}}
\end{equation}
has one term per pair and one per IMU.

\begin{assumption}[Kinematic regularity]\label{as:reg}
$\|\Om_j(t)\|\le\bar\Om$ and $\|\dot\Om_j(t)\|\le\bar\Om_1$ for $j=0,\dots,N$ and $t\ge0$.
\end{assumption}

\begin{theorem}[Modular observer]\label{thm:observer}
Let Assumption~\ref{as:reg} hold, the gains $\kI{j}>0$ be constant, and $\underline k_P\le\kP{Z}(t)\le\bar k_P$ with $\underline k_P>0$.
\begin{enumerate}
\item[(a)] If $\check R_Z=R_Z$ for every pair, $n\equiv0$ and $b$ is constant, then
\begin{equation}\label{eq:Vdot}
\dot V_{\mathrm{o}}=-2\sum_{Z}\kP{Z}\|\eps_Z\|^2+q_B,\qquad q_B:=2\,\eb{0}^{\top}\eps_U .
\end{equation}
\item[(b)] Under (a) with a fixed base, if $\Vo(0)<4$, then $E_Z\to I_3$ and $\eb{j}\to0$; if $\Vo(0)<2$, there are $c\ge1$ and $\gamma>0$ with $\Vo(t)\le c\,\Vo(0)\,e^{-\gamma t}$.
\item[(c)] Let Assumption~\ref{as:lf} hold and $n$, $\dot b$ be bounded on $[0,T]$, the rate error $\eb{0}$ of a moving base counting as the gyro noise $n_0$ of node~0. There are $\bar\nu\in(0,2)$, $\delta_0>0$ and $c_n,c_d,c_b$ such that $\Vo(0)\le\bar\nu$ and $\|n\|_\infty+\|d\|_\infty+\|\dot b\|_\infty\le\delta_0$, with $\|\cdot\|_\infty$ the supremum over $[0,T]$, imply $\Vo(t)<2$ and
\begin{equation}\label{eq:iss}
\begin{aligned}\sqrt{\Vod(t)}&\le e^{-\gamma t/2}\sqrt{\Vod(0)}\\&\quad+c_n\|n\|_\infty+c_d\|d\|_\infty+c_b\|\dot b\|_\infty\end{aligned}
\end{equation}
on $[0,T]$, where $\Vod$ is a strict Lyapunov function with $\underline c\,\Vo\le\Vod\le\bar c\,\Vo$.
\end{enumerate}
\end{theorem}

The bias terms of \eqref{eq:Vo} cancel pair by pair, so each pair contributes $-2\kP{Z}\|\eps_Z\|^2$ and nothing else. Adding IMU~$N+1$ adds the pair $X_{N+1}$, the estimate $\hat b_{N+1}$ and the term $-\eps_{X_{N+1}}$ in \eqref{eq:obs_b1}, and leaves the other equations and terms unchanged. The base enters only through $q_B$. If the base node is estimated in the same way, for instance as the tip IMU of a preceding link, its bias update contains the parent term $+\kI{0}\eps_U$, and adding $\|\eb{0}\|^2/\kI{0}$ to $\Vo$ cancels $q_B$, as the interaction wrench cancels between neighbouring links in \cite[Theorem~2]{YaqubiTAC}; otherwise $\eb{0}$ is an input of (c).

\emph{Proof.} (a) By \eqref{eq:err_E} and \eqref{eq:identities}, for a pair with parent $p$ and child $c$,
\begin{equation}\label{eq:trdot}
\tfrac{d}{dt}\tr(I_3-E_Z)=-2\kP{Z}\|\eps_Z\|^2-2\eb{c}^{\top}\hat R_Z^{\top}\eps_Z+2\eb{p}^{\top}\eps_Z ,
\end{equation}
and by \eqref{eq:obs_b1}, \eqref{eq:obs_bj} the bias terms of $c$ and $p$ in \eqref{eq:Vo} contribute $+2\eb{c}^{\top}\hat R_Z^{\top}\eps_Z$ and $-2\eb{p}^{\top}\eps_Z$. All of these cancel except the parent term of $U$, at node~0, which is $q_B$.

(b) By \eqref{eq:Vdot} and \eqref{eq:angle}, $\vartheta_Z\le\bar\vartheta:=\arccos(1-\Vo(0)/2)<\pi$, $e_b$ is bounded and $\int_0^\infty\|\eps\|^2dt\le\Vo(0)/(2\underline k_P)$. By \eqref{eq:identities}, $\Pa(\tilde xE)=\sk{G(E)x}$ with $G(E):=\frac12(\tr(E)I_3-E)$, and \eqref{eq:err_E} gives
\begin{equation}\label{eq:epsdot}
\dot{\epsb}_Z=-G(E_Z)(w_Z+\kP{Z}\eps_Z)+\epsb_Z\times\Om_p .
\end{equation}
Under Assumption~\ref{as:reg}, $\dot\eps$ is bounded, and Barbalat's lemma gives $\eps\to0$, hence $E_Z\to I_3$. Integrating \eqref{eq:epsdot} over $[t,t+\tau]$ gives $\int_t^{t+\tau}G(E_Z)w_Z\,ds\to0$ for every $\tau>0$; $G(E_Z)w_Z$ is uniformly continuous, so $G(E_Z)w_Z\to0$ and, with $G(E_Z)\to I_3$, $w\to0$. Solving for the biases from the base, $\eb{1}=\hat R_U^{\top}w_U$ and $\eb{j}=\hat R_{X_j}^{\top}(w_{X_j}+\eb{1})$, so
\begin{equation}\label{eq:C}
\|e_b\|\le\sqrt{2N}\,\|w\| ,
\end{equation}
and $e_b\to0$. If $\Vo(0)<2$, then $\bar\vartheta<\pi/2$, $\frac12\tr(I_3-E_Z)\le\|\epsb_Z\|^2\le\tr(I_3-E_Z)$, and the symmetric part of $G(E_Z)$ has eigenvalues at least $\cos\bar\vartheta$. Let
\begin{equation}\label{eq:Vod}
\Vod:=\Vo+\delta\sum_{Z}\epsb_Z^{\top}w_Z,\qquad\delta>0,
\end{equation}
whose cross term uses $\epsb_Z$ and enters only the analysis. By \eqref{eq:epsdot}, $\dot{\epsb}_Z^{\top}w_Z\le-\cos\bar\vartheta\,\|w_Z\|^2+(\bar k_P\|G\|+\bar\Om)\|\epsb_Z\|\|w_Z\|$, and since $\dot{\hat R}_Z$ is bounded and $\dot e_b$ is linear in $\eps$, $\sum_Z\epsb_Z^{\top}\dot w_Z\le\kappa_1\|\epsb\|\|e_b\|+\kappa_2\|\epsb\|^2$. With \eqref{eq:C} and Young's inequality, $\dot V_{\mathrm{o},\delta}\le-(2\underline k_P-\delta\kappa_3)\|\eps\|^2-\frac{\delta}{2}\cos\bar\vartheta\,\|w\|^2$; for $\delta$ small, $\Vod$ is equivalent to $\Vo$ and $\dot V_{\mathrm{o},\delta}\le-\gamma\Vod$.

(c) With noise, $w_Z$ in \eqref{eq:err_E} becomes $w_Z+\hat R_Zn_c-n_p$, with $w_U$ taken at $\eb{0}=0$, also in \eqref{eq:Vod}, and $n_0=\eb{0}$ for a moving base, $\dot e_b$ gains $\dot b$, and $\eps_Z=\epsb_Z+\delta_Z$ with $\|\delta_Z\|\le\|d_Z\|$, since $\|\vex\Pa(M)\|\le\|M\|$ and $\|\exp(\tilde d)-I_3\|\le\|d\|$. The cancellation of (a) leaves terms linear in $n$, $\delta_Z$ and $\dot b$, and the cross term of \eqref{eq:Vod} depends on them but not on their derivatives. On a sublevel set of $\Vod$ in the region of (b), with inputs below $\delta_0$, $\dot V_{\mathrm{o},\delta}\le-\gamma\Vod+c\sqrt{\Vod}(\|n\|+\|d\|+\|\dot b\|)$, and the comparison lemma \cite{Khalil2002} gives \eqref{eq:iss}.\hfill$\blacksquare$

\begin{figure}[t]
\centering
\includegraphics[width=\columnwidth]{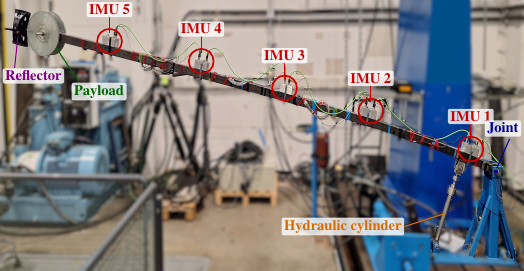}
\caption{Experimental single-link flexible manipulator platform for deformation-estimation validation, with five distributed IMUs and laser-tracker ground truth at the end point.}
\label{fig:SLFM_Setup}
\end{figure}

\begin{figure*}[t]
\centering
\subfloat[]{\includegraphics[width=0.48\textwidth]{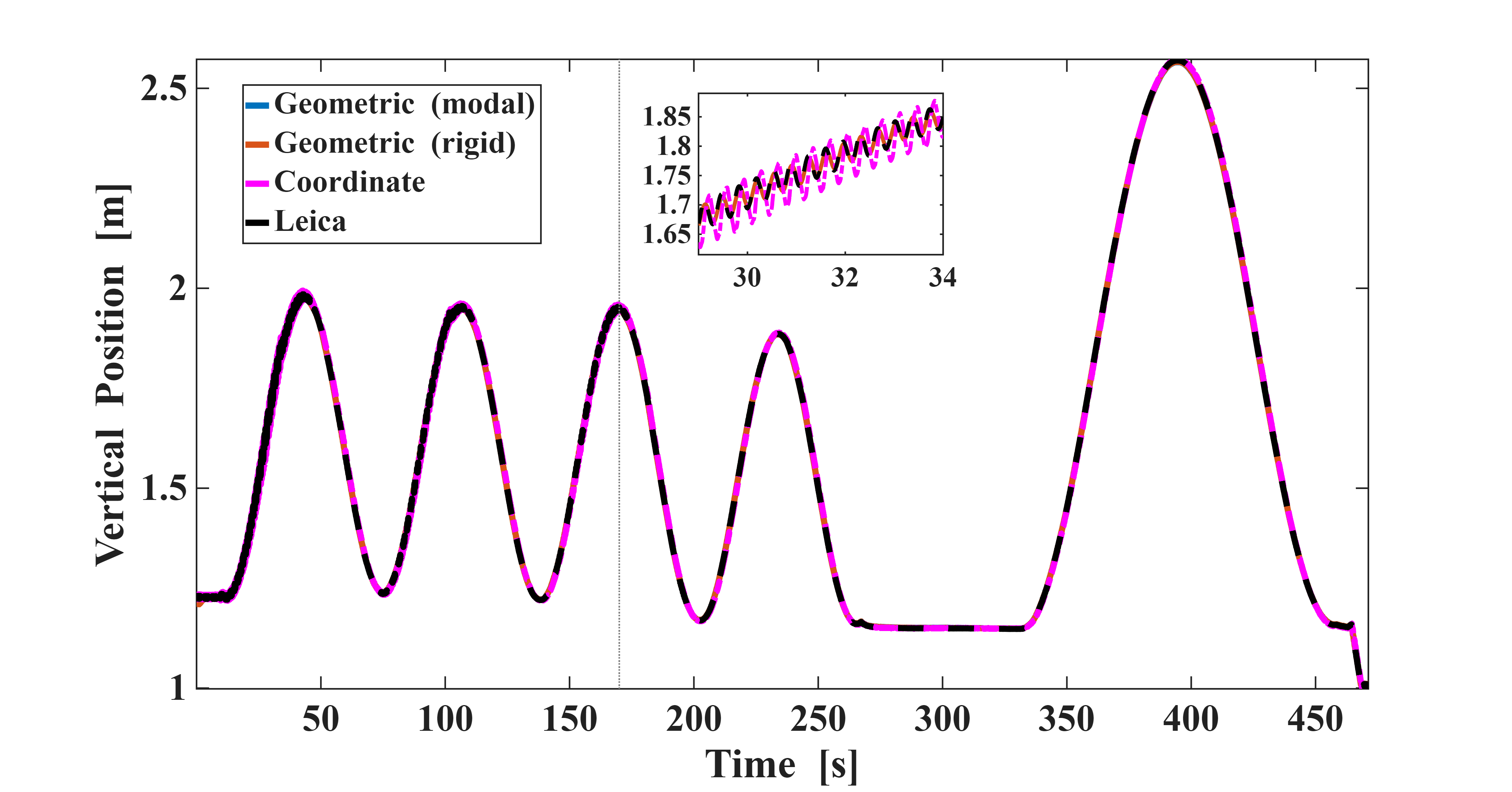}\label{fig:exp_Z}}
\hfill
\subfloat[]{\includegraphics[width=0.48\textwidth]{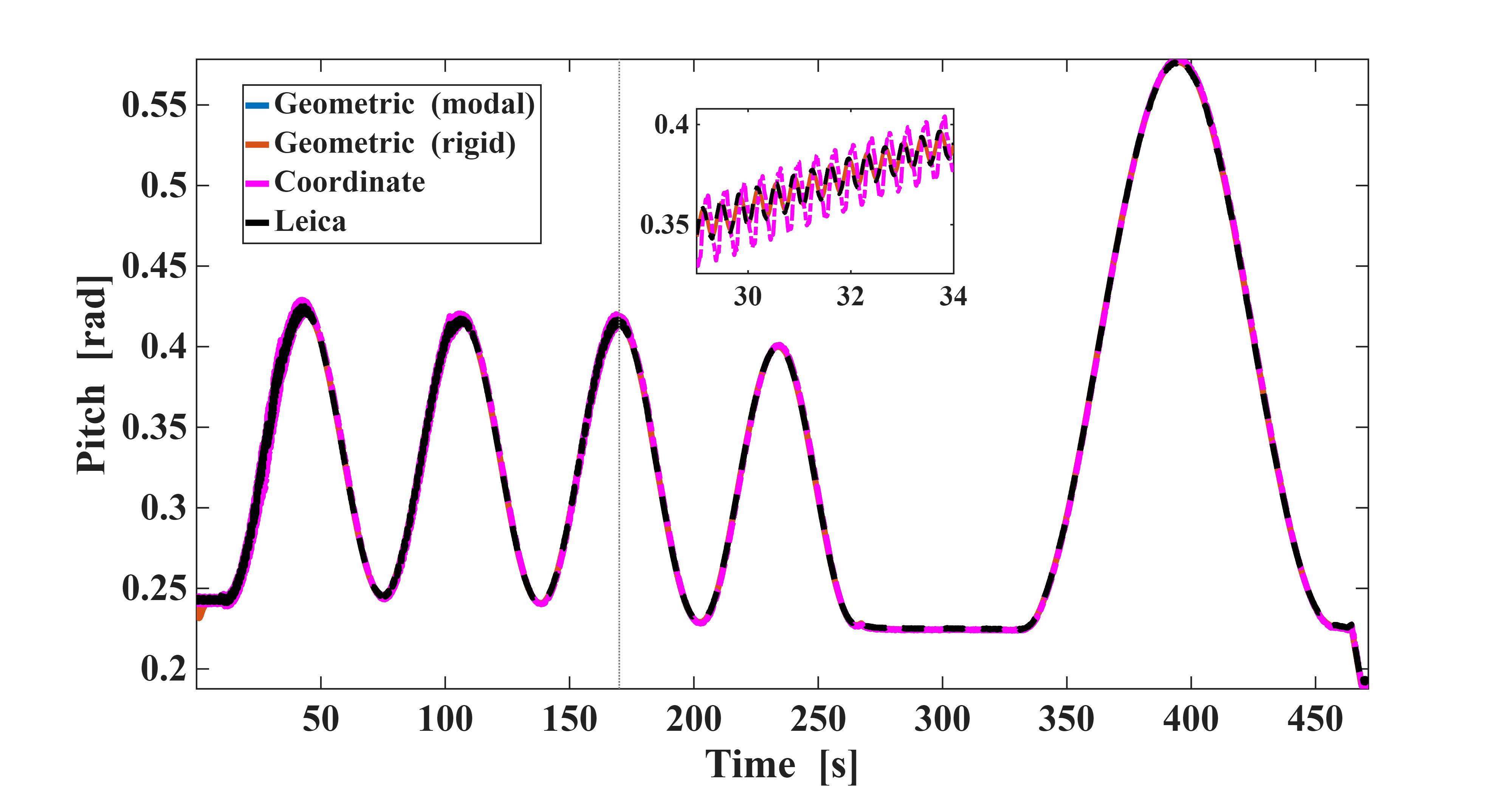}\label{fig:exp_pitch}}
\\[-1pt]
\subfloat[]{\includegraphics[width=0.48\textwidth]{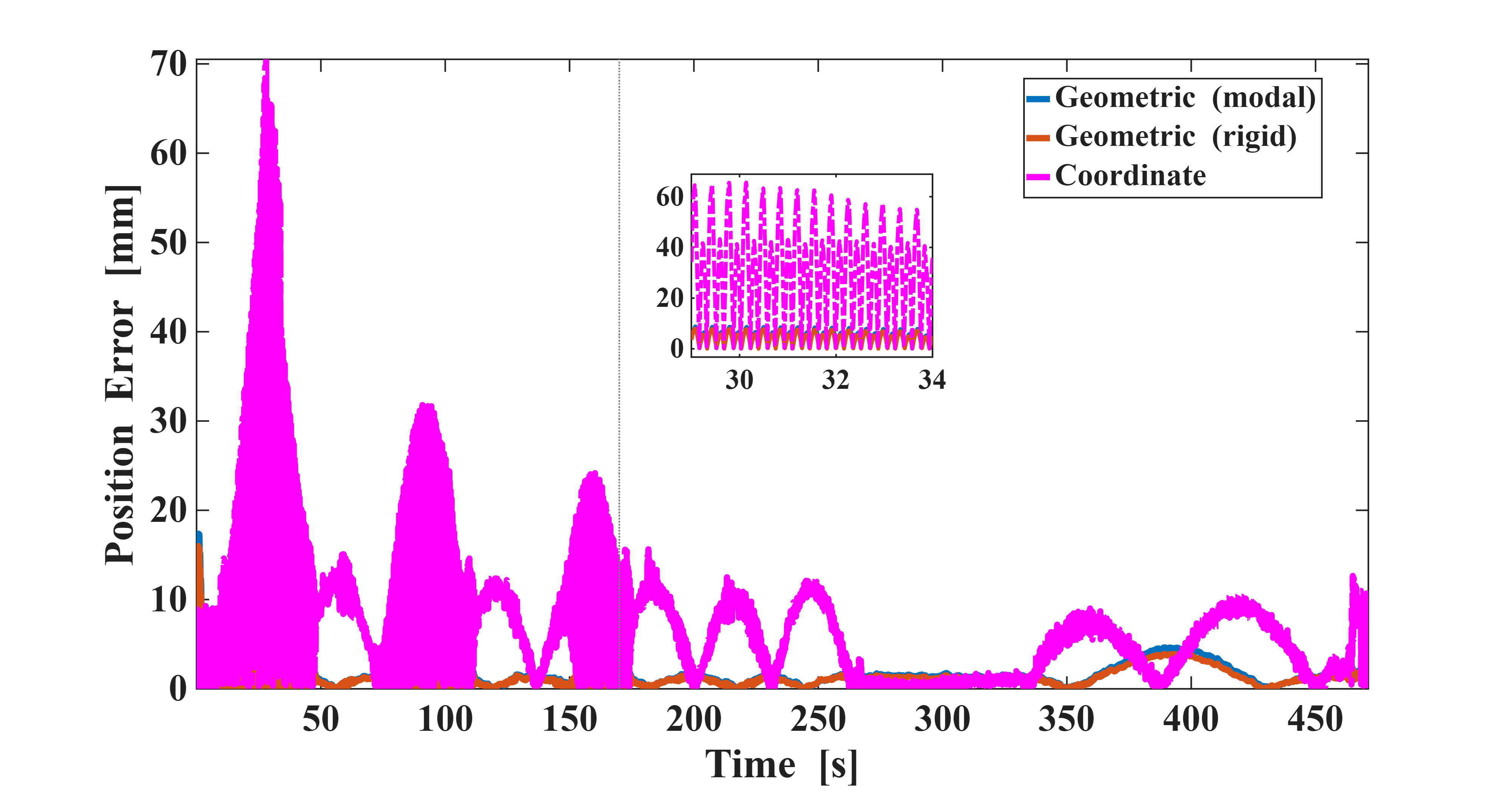}\label{fig:exp_eYZ}}
\hfill
\subfloat[]{\includegraphics[width=0.48\textwidth]{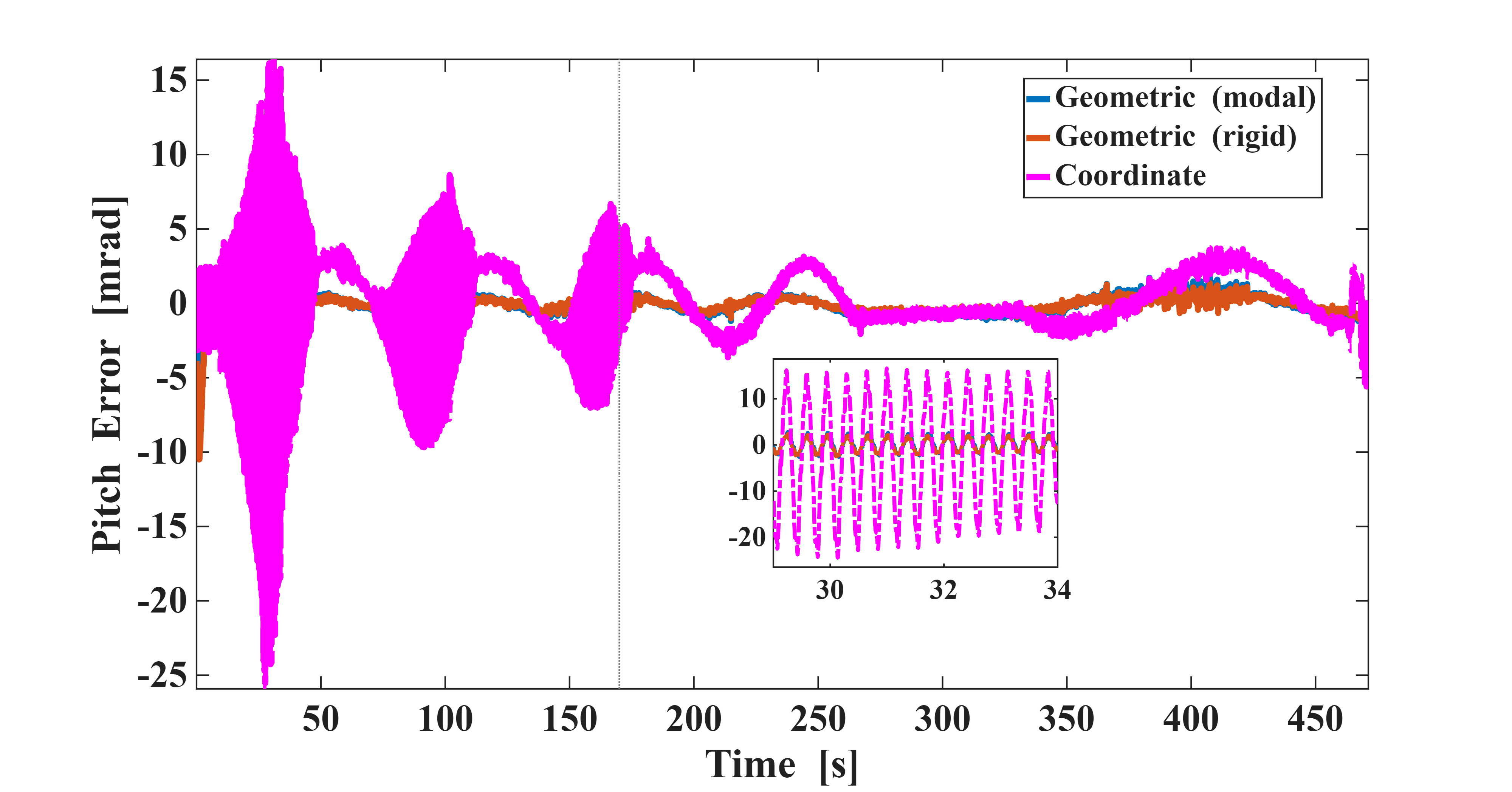}\label{fig:exp_epitch}}
\caption{End point after alignment to the tracker frame: (a)~vertical position, (b)~pitch, (c)~position error in the vertical plane, (d)~pitch error. Geometric observer with modal (blue) and piecewise rigid (orange) end point, coordinate chain \cite{BarjiniECC} (magenta), tracker (black, dashed). Insets: 29 to 34\,s; dotted line: end of the alignment window.}
\label{fig:exp_pose}
\end{figure*}

\section{Deformation, Pose and Twist}\label{sec:modal}
\subsection{Modal model and slopes}
As in \cite{YaqubiND}, with $m$ retained modes, the bending deformation is $r_{\xi d}(\xi,t)\approx\phi_d(\xi)^{\top}\eta_d(t)$, $d\in\{y,z\}$, with $\phi_d$ the stacked mode shapes of the beam clamped at the joint and the axial deformation neglected. For $R\in\SO$ with $(Re_x)_x>0$, let
\begin{equation}\label{eq:sigma}
\sigma(R):=\big[(Re_x)_y,\ (Re_x)_z\big]^{\top}/(Re_x)_x ,
\end{equation}
so that $\sigma(S(\xi))=[r'_{\xi y},r'_{\xi z}]^{\top}/(1+r'_{\xi x})$ by \eqref{eq:EB}, the tangent of the bending angle in planar bending. Conversely, $S(s):=R_z(\arctan s_y)R_y(-\arctan(s_z/\sqrt{1+s_y^2}))$ is the cross-section rotation with slopes $s=[s_y,s_z]^{\top}$. To first order in the slopes, \eqref{eq:pairs} gives $\sigma(R_{X_j})=\sigma(S(\xi_j))-\sigma(S(\xi_1))$, and
\begin{equation}\label{eq:slope_modal}
\sigma_d(R_{X_j})\approx\big(\phi'_d(\xi_j)-\phi'_d(\xi_1)\big)^{\top}\eta_d ,
\end{equation}
the higher-order terms being part of the modal residual below. Let $\Phi'_d$ have the rows $(\phi'_d(\xi_j)-\phi'_d(\xi_1))^{\top}$, $j=2,\dots,N$; for IMU~1 at the root, $\phi'_d(\xi_1)=0$.

\begin{assumption}[Modal observability]\label{as:rank}
$\operatorname{rank}\Phi'_y=\operatorname{rank}\Phi'_z=m$.
\end{assumption}
The minimal layout is IMU~1 and $m$ slope IMUs. With $t_j:=R_{X_j}e_x$ and $\varpi_j:=R_{X_j}\Om_j-\Om_1$, \eqref{eq:Rkin} gives $\dot t_j=\varpi_j\times t_j$ and
\begin{equation}\label{eq:sigma_dot}
\frac{d}{dt}\sigma(R_{X_j})=\frac{1}{t_{jx}^2}\begin{bmatrix}t_{jx}\dot t_{jy}-t_{jy}\dot t_{jx}\\ t_{jx}\dot t_{jz}-t_{jz}\dot t_{jx}\end{bmatrix}.
\end{equation}
The slope estimates are $\hat s_j:=\sigma(\hat R_{X_j})$ and $\dot{\hat s}_j$, given by \eqref{eq:sigma_dot} at $(\hat R_{X_j},\hat\varpi_j)$ with $\hat\varpi_j:=\hat R_{X_j}\Omh_j-\Omh_1$. With $\hat s_d$, $\dot{\hat s}_d$ their stacked components $d$,
\begin{equation}\label{eq:eta_hat}
\hat\eta_d=(\Phi'_d)^{\dagger}\hat s_d,\qquad \dot{\hat\eta}_d=(\Phi'_d)^{\dagger}\dot{\hat s}_d .
\end{equation}
Because of the innovation term in \eqref{eq:obs_X}, $\dot{\hat s}_j$ is a rate estimate from the corrected gyros, not the derivative of $\hat s_j$; on $\{(\hat R_{X_j}e_x)_x\ge c_0\}$ the two differ by at most $c\,\kP{X_j}\|\eps_{X_j}\|$.

\begin{figure*}[t]
\centering
\subfloat[]{\includegraphics[width=0.48\textwidth]{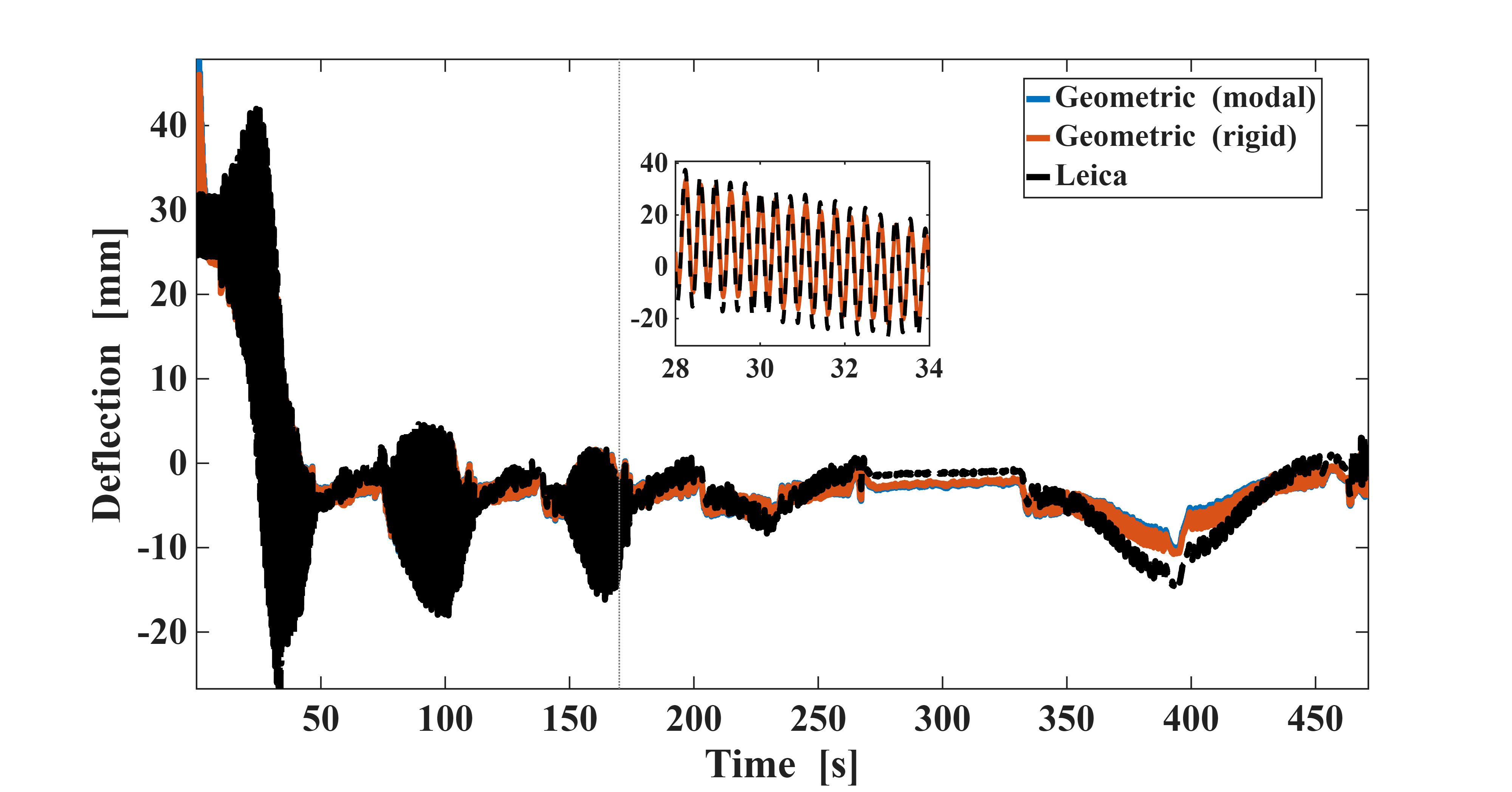}\label{fig:exp_defl}}
\hfill
\subfloat[]{\includegraphics[width=0.48\textwidth]{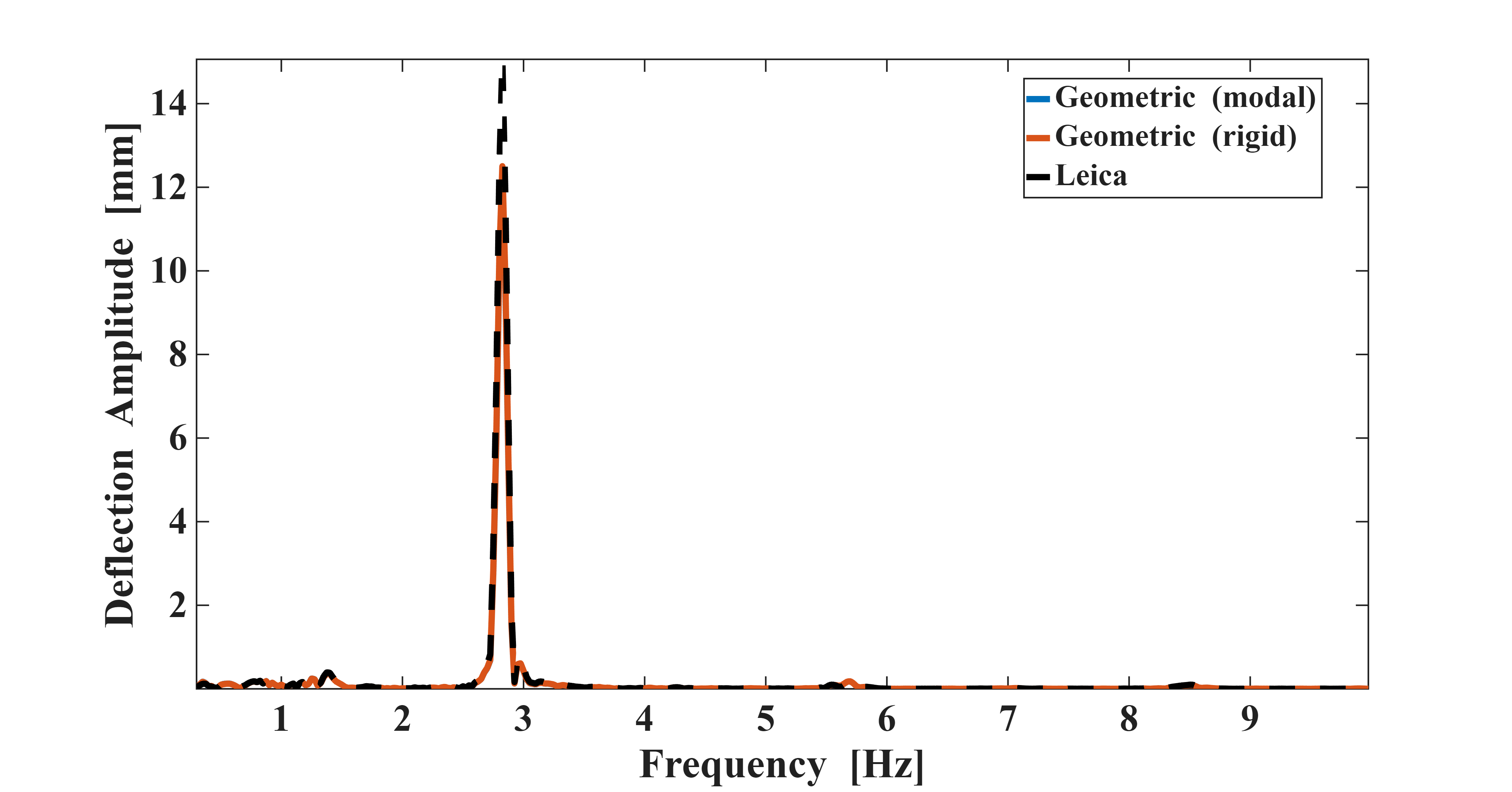}\label{fig:exp_spec}}
\\[-1pt]
\subfloat[]{\includegraphics[width=0.48\textwidth]{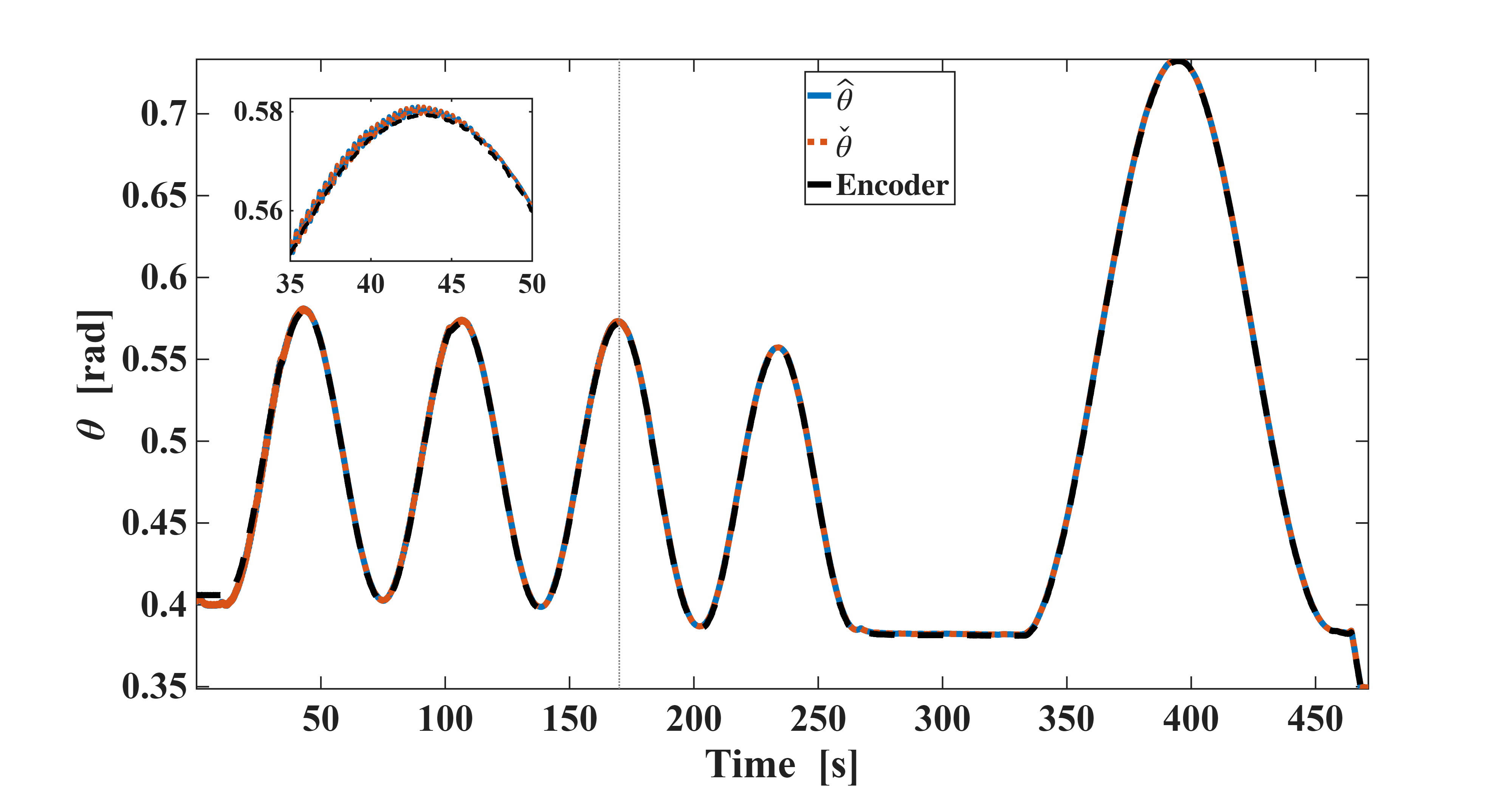}\label{fig:exp_joint}}
\hfill
\subfloat[]{\includegraphics[width=0.48\textwidth]{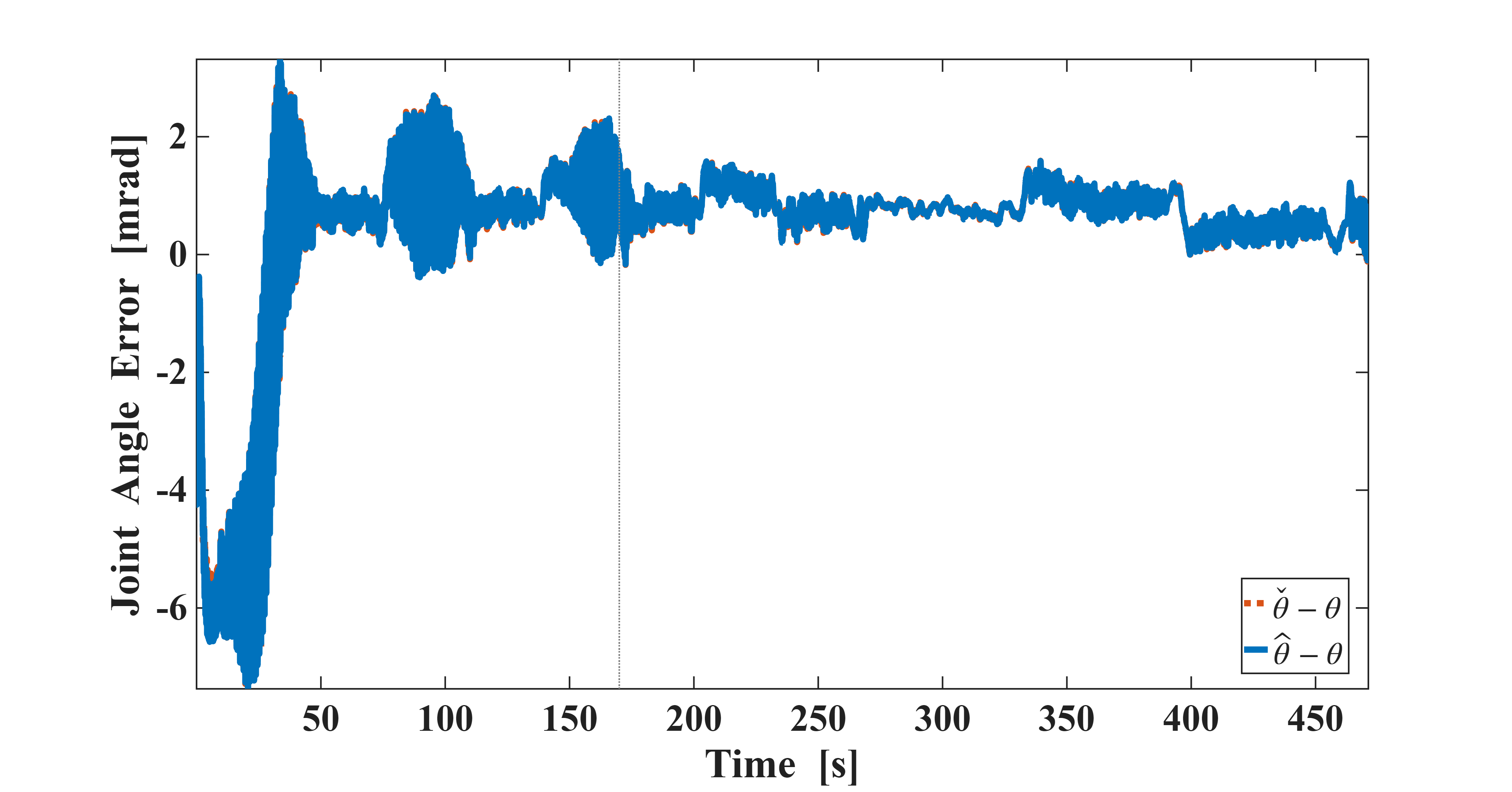}\label{fig:exp_jointerr}}
\caption{Flexibility and joint reconstruction: (a)~in-plane tip deflection in the joint frame of the encoder, modal (blue) and piecewise rigid (orange) end points, each shifted by a constant fitted on the alignment window, and tracker point (black, dashed), all relative to the tracker mean on that window, inset 28 to 34\,s; (b)~its amplitude spectrum above 0.3\,Hz over 10 to 50\,s; (c)~joint angle from the observer (blue) and from the accelerometers alone (orange, dotted) against the encoder (black, dashed), inset 35 to 50\,s; (d)~their errors; dotted line as in Fig.~\ref{fig:exp_pose}.}
\label{fig:exp_flex}
\end{figure*}

\subsection{Pose and twist}
The deformation and slope estimates are
\begin{equation}\label{eq:defl}
\hat r_\xi(\xi)=\begin{bmatrix}0\\ \phi_y(\xi)^{\top}\hat\eta_y\\ \phi_z(\xi)^{\top}\hat\eta_z\end{bmatrix},\qquad \hat s(\xi)=\begin{bmatrix}\phi'_y(\xi)^{\top}\hat\eta_y\\ \phi'_z(\xi)^{\top}\hat\eta_z\end{bmatrix},
\end{equation}
and the section rotation is $\hat S(\xi):=S(\hat s(\xi))$. Let $\hat\zeta(\xi)$ be the body angular velocity of $\hat S(\xi)$ for the slope rates from $\dot{\hat\eta}$. Removing the bending at $\xi_1$ from the joint pair gives the link frame, from which the joint angle follows, and the link rate,
\begin{equation}\label{eq:link}
\hat R_J=\hat R_U\hat S(\xi_1)^{\top},\qquad \hat\omega=\hat S(\xi_1)\big(\Omh_1-\hat\zeta(\xi_1)\big).
\end{equation}
For a fixed base with $F_0$ at the joint point, the end point at $\xi=L$ has the position $\hat R_J\hat q$, $\hat q:=Le_x+\hat r_\xi(L)$, the attitude $\hat R_J\hat S(L)$, and the body twist $[\hat\omega_e^{\top},\hat v_e^{\top}]^{\top}$ with
\begin{equation}\label{eq:twist}
\hat\omega_e=\hat S(L)^{\top}\hat\omega+\hat\zeta(L),\qquad \hat v_e=\hat S(L)^{\top}\big(\hat\omega\times\hat q+\dot{\hat r}_\xi(L)\big);
\end{equation}
a moving base adds its own twist, transported to the joint point. The observer thus returns the end point pose and twist on $\SE$ and the deformation field with its rate.

\emph{Signal errors.} Let $\epsilon_D$ bound on $[0,T]$, for some $\eta^{*}(t)$, the residuals of \eqref{eq:slope_modal} and their time derivatives, and those of $r_\xi(L)$, $\dot r_\xi(L)$ and of the slopes and slope rates at $\xi_1$ and $L$ at $(\eta^{*},\dot\eta^{*})$; $\epsilon_D$ collects modal truncation, mode-shape mismatch, the higher-order slope terms and deviations from \eqref{eq:EB}.

\begin{proposition}[Signal errors]\label{prop:signals}
Let Assumptions~\ref{as:reg} and~\ref{as:rank} hold with $n\equiv0$, and let $\bar\nu\in(0,2)$ be such that $(\hat R_{X_j}e_x)_x\ge c_0>0$ on $\{\Vo\le\bar\nu\}$. On that set, $\vartheta_Z\le\frac{\pi}{2}\sqrt{\Vo}$ for every pair and $\|\Omh_j-\Om_j\|\le\sqrt{\kI{j}\Vo}$, and there are $\ell$, $c'$ such that the errors of $\hat\eta$, $\dot{\hat\eta}$, of the deformation and its rate, of $\hat R_J$, $\hat\omega$ and of the end point pose and twist are at most $\ell\sqrt{\Vo}+c'\epsilon_D$.
\end{proposition}
\begin{IEEEproof}
The first two bounds follow from \eqref{eq:angle} with $1-\cos\vartheta\ge2\vartheta^2/\pi^2$ and from \eqref{eq:Vo}. On $\{(Re_x)_x\ge c_0\}$, $\sigma$ and \eqref{eq:sigma_dot} are Lipschitz in $(R,\varpi)$, $\|\hat\varpi_j-\varpi_j\|\le\|\eb{j}\|+\|\eb{1}\|+\bar\Om\vartheta_{X_j}$, and $\|(\Phi'_d)^{\dagger}\|$ is finite by Assumption~\ref{as:rank}; $S$, $\hat\zeta$, \eqref{eq:link} and \eqref{eq:twist} are smooth in these quantities on bounded sets.
\end{IEEEproof}
With noise, $\|\Omh_j-\Om_j\|$ gains $\|n_j\|$, and by Theorem~\ref{thm:observer}(c) the signal errors are bounded by a decaying term plus $c(\|n\|_\infty+\|d\|_\infty+\|\dot b\|_\infty)+c'\epsilon_D$.

\section{Experiment}\label{sec:exp}
The experiment checks the reconstruction of the pair rotations, the observer assembled pair by pair from five IMUs, and the modal reconstruction of the flexibility.

\begin{figure*}[t]
\centering
\subfloat[]{\includegraphics[width=0.48\textwidth]{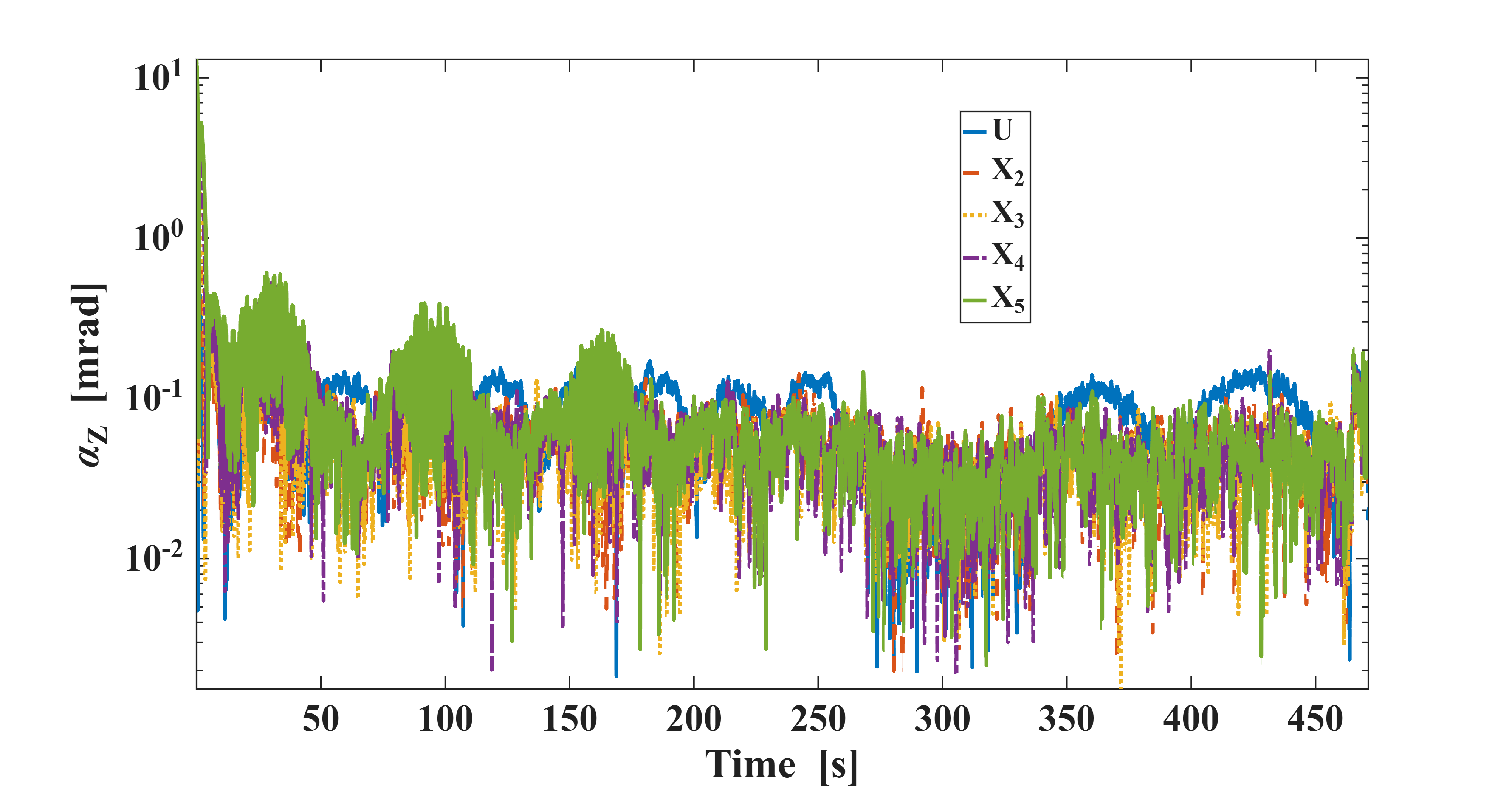}\label{fig:exp_innov}}
\hfill
\subfloat[]{\includegraphics[width=0.48\textwidth]{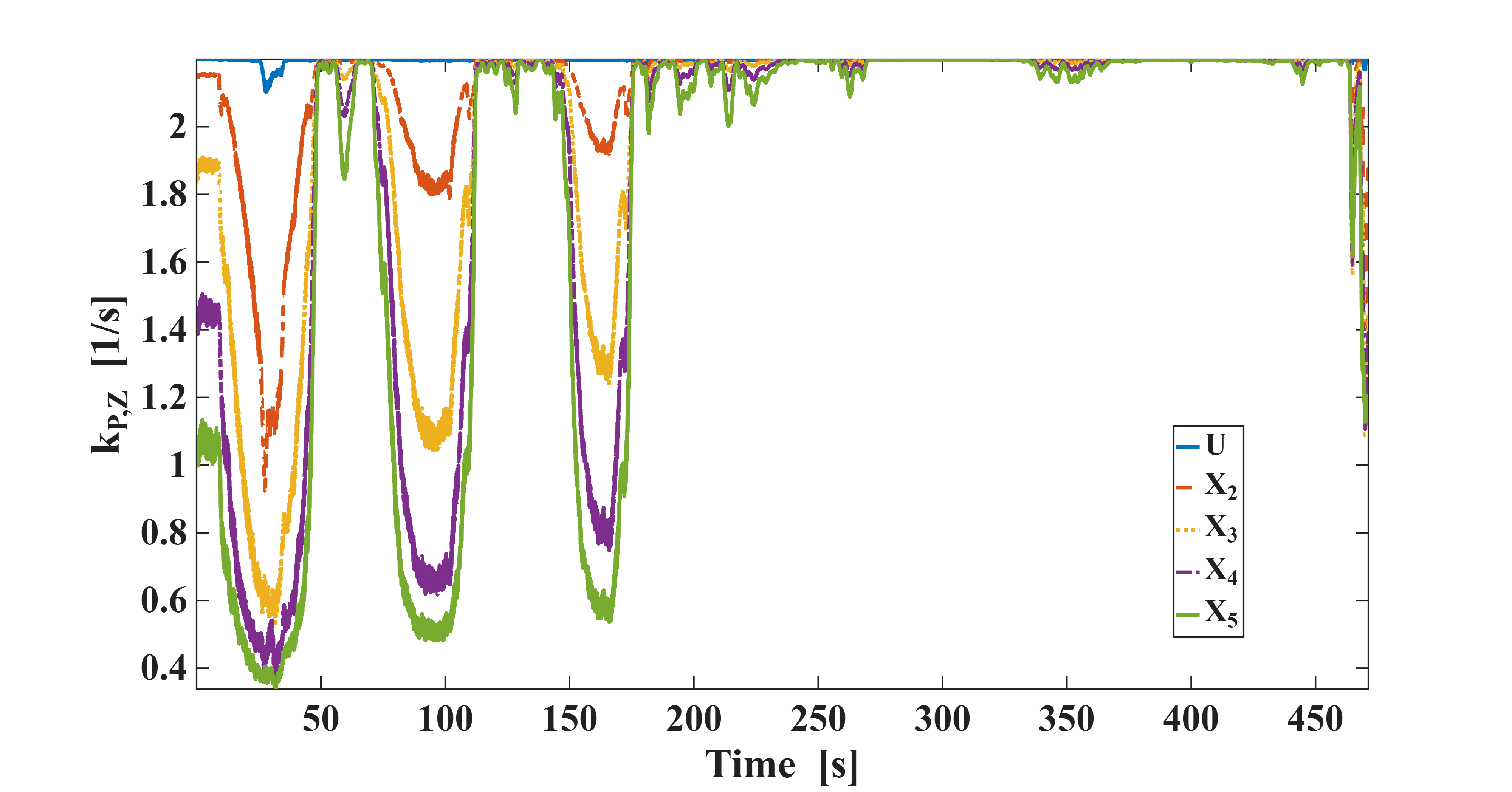}\label{fig:exp_kp}}
\\[-1pt]
\subfloat[]{\includegraphics[width=0.48\textwidth]{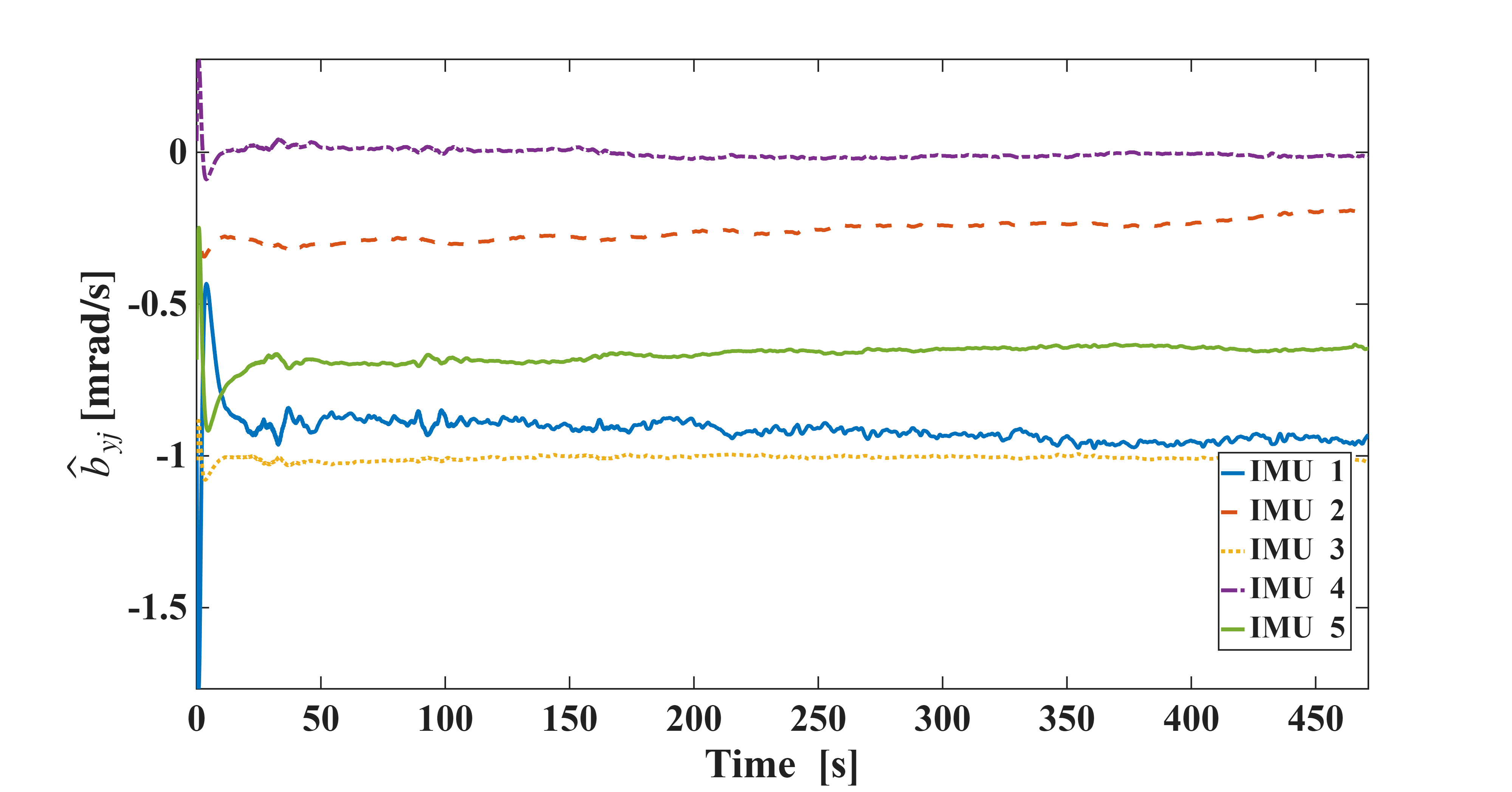}\label{fig:exp_bias}}
\hfill
\subfloat[]{\includegraphics[width=0.48\textwidth]{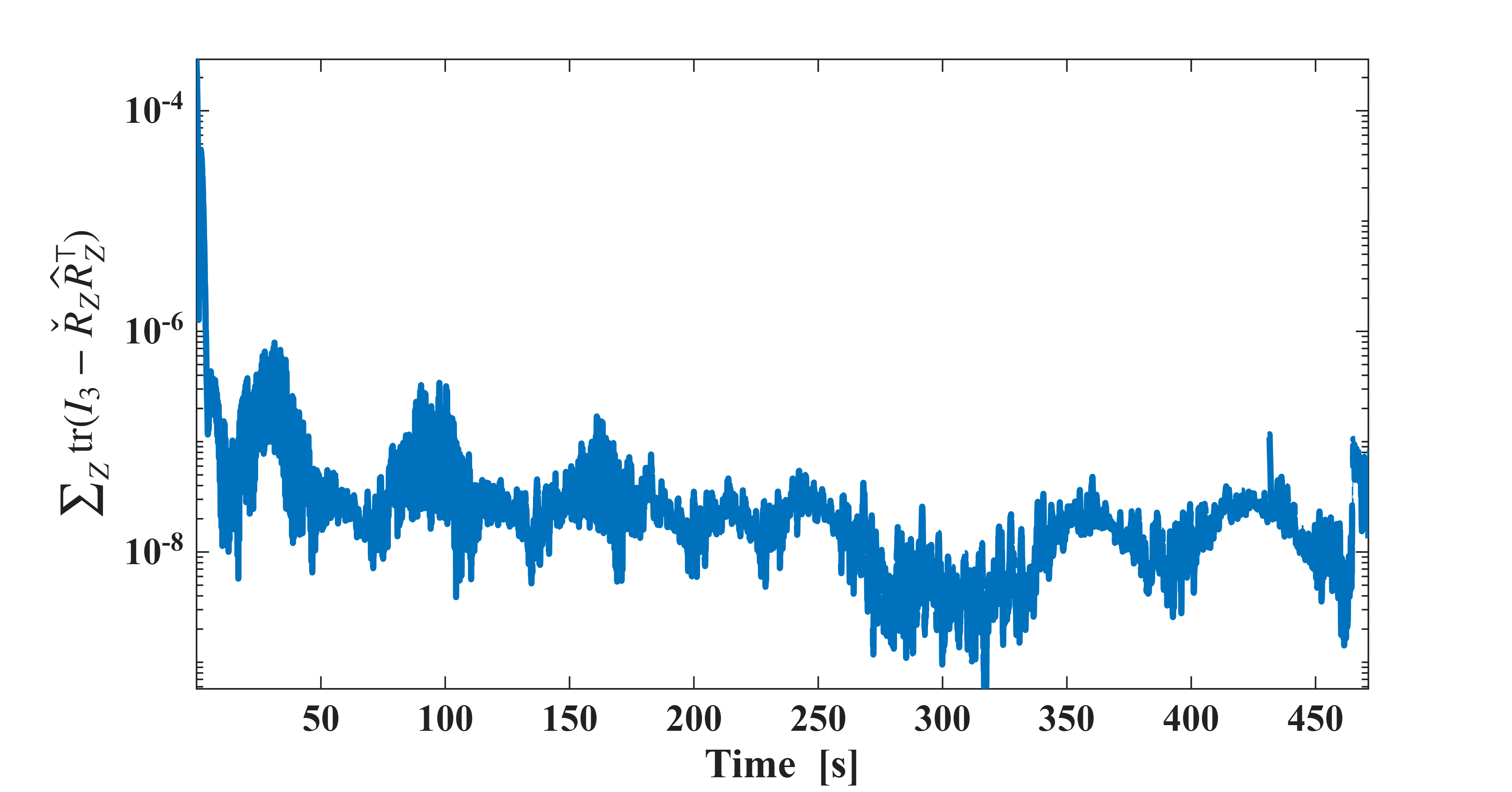}\label{fig:exp_vo}}
\caption{Observer on the experiment, for the pairs $Z\in\{U,X_2,\dots,X_5\}$: (a)~principal angle $\alpha_Z$ between the reconstructed and estimated pair rotations, (b)~gated proportional gains $\kP{Z}(t)$, 1\,s moving mean, (c)~gyro bias estimates about the joint axis, (d)~reconstructed-rotation residual $\sum_Z\tr(I_3-\check R_Z\hat R_Z^{\top})=2\sum_Z(1-\cos\alpha_Z)$; (a) and (d) on a logarithmic scale.}
\label{fig:exp_obs}
\end{figure*}

\subsection{Setup and implementation}
The observer runs offline on data recorded on the hydraulic single-link flexible manipulator of \cite{BarjiniECC} (Fig.~\ref{fig:SLFM_Setup}): a 4.5\,m steel beam with a $60\times60\times3$\,mm hollow section and a payload of 20\,kg at the end point, moving in a vertical plane on a fixed base, actuated by a hydraulic cylinder, with five Murata SCHA63T IMUs at $\xi_j=0.68$, $1.53$, $2.55$, $3.51$ and $4.44$\,m from the joint and the reflector of a Leica AT960 laser tracker at the end point. Signals are logged at irregular intervals, 1\,ms median and 680 samples per second on average, and processed at the recorded times, counted from the start of the run; the tracker and the joint encoder are used only for evaluation. The pairs are $U$, from the base to IMU~1, and $X_j$, from IMU~1 to IMU~$j=2,\dots,5$. The joint axis $A$ is horizontal, so no direction is of type (iii), and it is the in-plane bending axis, so $U$ is reconstructed by \eqref{eq:atan2}; lateral bending is set to its zero prior in every pair. The gains are $\kI{j}=0.07\,\mathrm{s}^{-2}$ and $\kP{Z}=\max\{0.26,\,2.2/(1+(m_Z/0.45)^2)\}\,\mathrm{s}^{-1}$, with $m_Z$ the larger 0.9\,Hz high-pass accelerometer residual of the two IMUs of the pair in m/s$^2$, a heuristic indicator of reconstruction reliability within the bounds of Theorem~\ref{thm:observer}; the gyros are low-pass filtered at 18\,Hz (first order) and the specific forces at 0.5\,Hz (fourth order) in a frame rotated with the gyros; all filters of the observer are causal. One mode is used, $m=1$: the first mode shape of the bare beam clamped at the joint, an admissible basis as in \cite[eqs.~(89) to (92)]{YaqubiND}, with the rows $\phi'_d(\xi_j)-\phi'_d(\xi_1)$ of Section~\ref{sec:modal}. Only its shape enters; its frequency, 3.45\,Hz, differs from the measured 2.83\,Hz, as the payload, the servo-held hydraulic joint and the controller gains make the root a frequency-dependent boundary \cite{YaqubiND}. A second mode would raise the condition number of $\Phi'_z$ to 22. The sign conventions of the gyros and accelerometers and the roll and yaw mounting of each IMU follow from the IMU data on 5 to 170\,s. On the same interval the tracker frame is aligned by the heading of its motion plane and by one translation common to all estimates, and each estimate keeps its own zero of the joint angle and its own axial offset of the end point, constants of its kinematic model that also absorb the static shape error of the uncalibrated IMU mounting pitch; the IMUs observe neither the heading nor these constants. Only these constants are fitted, and they are fixed after 170\,s. The RMSE values after 170\,s, of which 2\,\% is vibrating, characterize mostly quiet operation; the vibration is assessed through the peak errors over the run and the first-mode response on 10 to 50\,s, computed after linear interpolation onto a uniform grid at the 702\,Hz mean rate of that window. The tracker measures the position and one angle, so the in-plane components of the end point pose and twist \eqref{eq:twist} are compared. For comparison, the piecewise rigid end point $\sum_j\lambda_j\hat R_U\hat R_{X_j}e_x$, with $\lambda_j$ the length of the beam segment nearest IMU~$j$ and $\hat R_{X_1}:=I_3$, and the piecewise rigid coordinate chain of \cite{BarjiniECC} ($k_P=7.04$, $k_I=0.198$), logged with the data in its published implementation, are shown; this compares complete implementations and does not separate the contributions of the geometry, the preprocessing and the tuning.

\subsection{Results}
Fig.~\ref{fig:exp_pose} compares the end point. After the first 5\,s, the pitch error of the geometric observer stays within 2.8\,mrad, also during the vibration intervals, where the coordinate chain deviates by up to 27\,mrad (insets of Fig.~\ref{fig:exp_pitch} and~\ref{fig:exp_epitch}). After 170\,s, the pitch RMSE is 0.63\,mrad for the modal end point, 0.44\,mrad for the piecewise rigid one and 1.63\,mrad for the coordinate chain, and the position RMSE in the vertical plane is 1.9, 1.6 and 5.9\,mm. Against central differences of the tracker data, with estimate and reference passed through the same zero-phase 10\,Hz low-pass, the in-plane end point velocity of the observer has an RMSE of 2.2\,mm/s, for a tracker speed of 25\,mm/s RMS, and its pitch rate 1.4\,mrad/s, for a tracker pitch rate of 6.0\,mrad/s RMS. The modal and piecewise rigid end points nearly coincide; the modal reconstruction adds the distributed deformation and its rates used by model-based controllers \cite{YaqubiTAC}, not end point accuracy.

The first bending mode, at 2.83\,Hz, is reconstructed with 82\,\% of its amplitude by the modal reconstruction and 83\,\% by the piecewise rigid one, with a phase lag of $13^\circ$, of which the 18\,Hz gyro filter accounts for $8.9^\circ$ (Fig.~\ref{fig:exp_defl} and~\ref{fig:exp_spec}); the tracker checks the end point, not the deformation between the IMUs. After 170\,s, the joint angle of the observer and that of the accelerometers alone both have an RMSE of 0.81\,mrad against the encoder, as $\alpha_U$ is small (Fig.~\ref{fig:exp_joint} and~\ref{fig:exp_jointerr}). The latter error, at most 1.6\,mrad, combines the reconstruction error of $U$ with those of the estimated bending at $\xi_1$ and of the zero alignment, so it does not measure $d_U$ directly or establish Assumption~\ref{as:lf}.

Let $\alpha_Z\in[0,\pi]$ be the principal angle of $\check R_Z\hat R_Z^{\top}$, the disagreement between the reconstructed and the estimated rotation of pair $Z$; the observer uses $\eps_Z=\sin(\alpha_Z)a_Z$, with $a_Z$ the axis of $\check R_Z\hat R_Z^{\top}$. After 170\,s, the 95\,\% quantile of $\alpha_Z$ is at most 0.14\,mrad for every pair, $\kP{Z}$ stays within its bounds and the bias estimates about the joint axis vary by less than 0.11\,mrad/s (Fig.~\ref{fig:exp_obs}). Pairing the same IMUs in series, $X_j$ from IMU~$j-1$ to IMU~$j$, instead of the star layout changes the end point by at most 2.2\,mm. Since $R_Z\hat R_Z^{\top}=\exp(-\tilde d_Z)\check R_Z\hat R_Z^{\top}$, the attitude error of each pair differs from $\alpha_Z$ by at most $\|d_Z\|$. These show consistent operation, in line with the bounded-error behaviour of Theorem~\ref{thm:observer}(c); the bias errors themselves are not observed.

In the vertical plane of motion, the joint and in-plane bending directions are reconstructed with conditioning one. Lateral bending has the two-angle conditioning $s_2$ of \eqref{eq:s2}, between 0.3 and 0.6 here, so a lateral accelerometer offset $\delta_a$ gives an angle error of about $\delta_a/(\|g\|s_2)$; with uncalibrated offsets the zero prior is the better choice, and reconstructing lateral bending raises the position RMSE in the vertical plane after 170\,s from 1.9 to 12\,mm.

\section{Conclusion}\label{sec:concl}
An IMU network on a flexible link has been observed with one complementary filter on $\SO$ per IMU pair and one gyro-bias estimate per IMU. The shared innovations make the observer Lyapunov function a sum of per-pair and per-IMU terms, and the observer is locally ISS with respect to reconstruction errors, gyro noise and bias drift, with accuracy conditional on bounded reconstruction errors. Mode shapes convert the estimated rotations into the deformation field and the end point pose and twist. On a 4.5\,m hydraulic flexible link with five IMUs, after initialization the observer follows the end point pitch through the vibration within 3\,mrad, where a coordinate IMU chain deviates by up to 27\,mrad. The interface term at the base is the port through which links are joined; manipulators with in-link IMUs on every link and the closed loop with the modular controller of \cite{YaqubiTAC} are the subjects of subsequent work.

\end{document}